\documentclass[letterpaper]{article} 
\usepackage{aaai2027}  
\usepackage[hyphens]{url}  
\usepackage{graphicx} 
\usepackage{natbib}  
\usepackage{caption} 
\usepackage{algorithm}
\usepackage{algorithmic}

\usepackage{newfloat}
\usepackage{listings}
\DeclareCaptionStyle{ruled}{labelfont=normalfont,labelsep=colon,strut=off} 
\floatstyle{ruled}
\newfloat{listing}{tb}{lst}{}
\floatname{listing}{Listing}

\usepackage{booktabs}

\usepackage{colortbl}
\usepackage{makecell}

\newcommand{\method}{\textsc{MF-OPD}}

\usepackage{amsmath}
\usepackage{amssymb}

\title{MF-OPD: On-Policy Distillation for Multi-Task Flow VLAs}

\author{
Yifan Chang\textsuperscript{\rm 1,4},
Jiangnan Shao\textsuperscript{\rm 3},
Xiaofeng Wang\textsuperscript{\rm 5},
Guosheng Zhao\textsuperscript{\rm 5},
Xinyu Zhou\textsuperscript{\rm 2},
Hengtao Li\textsuperscript{\rm 3},
Boyuan Wang\textsuperscript{\rm 1,4},
Guan Huang\textsuperscript{\rm 2},
Zheng Zhu\textsuperscript{\rm 2}\corresponding,
Xingang Wang\textsuperscript{\rm 1}\corresponding
}
\affiliations{
\textsuperscript{\rm 1}CASIA\quad
\textsuperscript{\rm 2}GigaAI\quad
\textsuperscript{\rm 3}HKUST (GZ)\quad
\textsuperscript{\rm 4}UCAS\quad
\textsuperscript{\rm 5}THU
}

\begin{document}

\maketitle

\begin{abstract}

Vision-language-action (VLA) models have recently achieved remarkable progress through large-scale pretraining followed by supervised fine-tuning and reinforcement learning, particularly with the emergence of flow-based policies. However, existing post-training methods primarily optimize individual manipulation tasks and struggle to extend to multi-task settings. A promising direction is On-Policy Distillation (OPD), which enables continual policy improvement from student-generated trajectories, but adapting OPD to flow-based VLA models remains an open challenge. In this paper, we propose \textbf{MF-OPD}, the first On-Policy Distillation framework for flow-based VLA models, enabling effective multi-task post-training while remaining practical for real-world robotic deployment. Building on the ReinFlow formulation, we recast the deterministic flow sampling process as a stochastic one and derive a per-step on-policy distillation objective over continuous action chunks. To eliminate the need for expensive online teacher interaction, we introduce an \emph{Offline Observation Buffer}, which preserves on-policy supervision by accumulating observations from student rollouts. Furthermore, we propose \emph{Teacher Confidence Weighting} to mitigate unreliable supervision under out-of-distribution observations, leading to more stable and effective optimization. Extensive experiments in both simulation and real-world environments demonstrate that MF-OPD consistently outperforms existing post-training baselines on diverse multi-task manipulation benchmarks, achieving an average improvement of 19.3\% in simulation and 36.7\% on real-world tasks while remaining practical for deployment on physical robots.

\end{abstract}

\section{Introduction}

Vision-language-action (VLA) models~\cite{pi0,pi0.5,gigabrain0,gr00t,kim2024openvla} have recently emerged as a promising paradigm for general-purpose robot manipulation by adapting large vision-language models~\cite{zhang2026qwen,qin2025star, fvq} to action generation. Recent flow-based VLA policies~\cite{pi0,pi0.5} further improve action modeling by representing actions as continuous flow trajectories, while large-scale pretraining~\cite{cai2026xiaomi, gigabrain0} followed by supervised fine-tuning (SFT)~\cite{ye2026starvla} and reinforcement learning (RL)~\cite{li2025simplevla, gigabrain0.5m, pi0.6, li2025gr} has substantially advanced policy performance. Despite these impressive achievements, existing post-training methods have primarily focused on optimizing individual manipulation tasks.

\begin{figure*}[!t]
\centering
\includegraphics[width=1.0\textwidth]{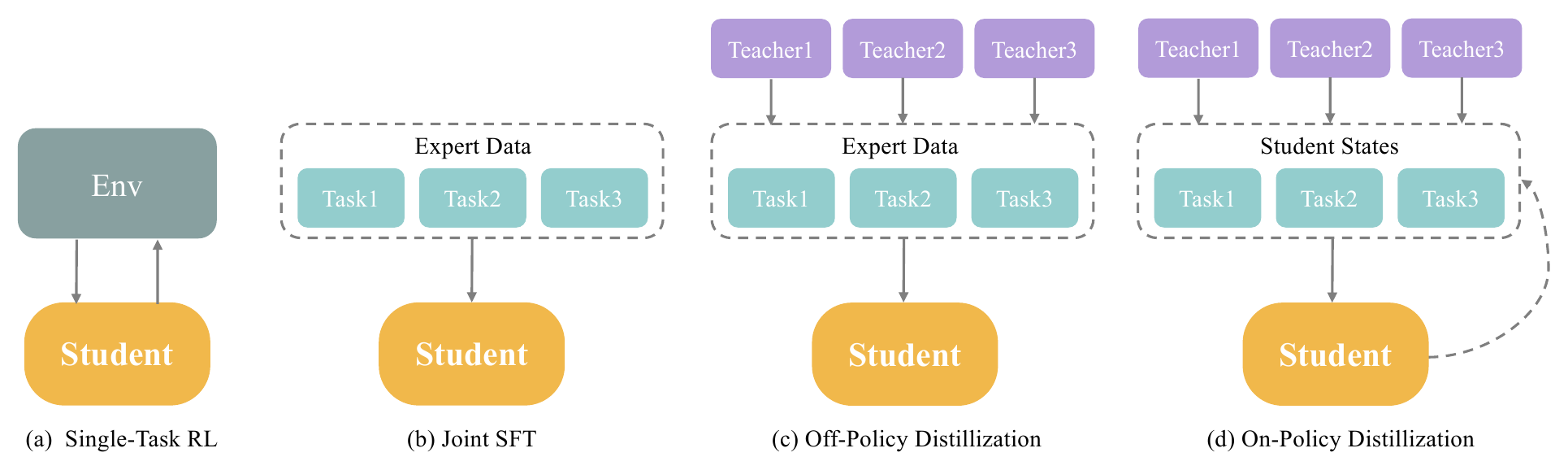}
\caption{Comparison of VLA post-training methods for manipulation.
Single-task RL trains one specialist per task but requires multiple deployable models.
Joint SFT fine-tunes one student on all tasks but suffers from skill interference.
Off-policy distillation supervises the student only on expert demonstrations.
\method{} performs on-policy distillation by supervising the student on its own visited observations, enabling one policy to match specialist performance.}
\label{fig:teaser}
\end{figure*}

However, real-world robotic assistants are expected to continually acquire and improve a wide range of manipulation skills~\cite{wang2026zero2skill} rather than excel at only a single task~\cite{fu2026mergevla, mave}. Existing post-training paradigms (Figure~\ref{fig:teaser} (a-c)) are not well suited for this objective. Most RL-based post-training methods are designed for task-specific optimization and are difficult to extend to diverse manipulation tasks~\cite{Vla-rft, wam-step}. Simply combining demonstrations from different tasks during SFT often introduces optimization conflicts and weakens task-specific performance~\cite{zhou2025chatvla, luo2026coral}. More fundamentally, current distillation methods remain off-policy, supervising the student only with fixed expert demonstrations instead of its own evolving behaviors~\cite{jeon2026shallow}. As a result, existing VLA models lack an effective mechanism for continual multi-task improvement.

Recently, On-Policy Distillation (OPD)~\cite{gu2024minillm, flow-opd, zhou2026danceopd} has shown remarkable success in improving large language models~\cite{touvron2023llama} by allowing teachers to supervise trajectories generated by the continually evolving student policy~\cite{xiao2026mimo, zhao2026self}. Rather than learning exclusively from static datasets, OPD continually adapts supervision to the student's current behavior, making it particularly attractive for multi-task post-training. Nevertheless, extending this paradigm to flow-based VLA models presents several unique challenges.
First, it remains unclear how OPD should be transferred to flow-based VLAs, whose continuous action chunks are produced by a deterministic flow process that admits no tractable likelihood for the reverse KL objective. Second, unlike language models where online interaction is inexpensive, collecting robot rollouts is time-consuming and costly, making conventional online OPD impractical for physical robots. Finally, as student policies gradually explore unseen states, teacher predictions become increasingly unreliable under out-of-distribution observations, potentially introducing unstable supervision during optimization.


To address these challenges, we propose \textbf{MF-OPD} (\textbf{M}ulti-task \textbf{F}low \textbf{O}n-\textbf{P}olicy \textbf{D}istillation), a practical on-policy distillation framework for multi-task flow-based VLA models. Building upon the ReinFlow formulation~\cite{zhang2026reinflow}, we derive an on-policy distillation objective for flow-based VLA models through a stochastic reformulation of deterministic flow dynamics. To make on-policy distillation practical for real-world robots, we introduce an \textit{Offline Observation Buffer}, which accumulates observations from student rollouts, enabling teacher supervision over the student-induced state distribution without requiring online environment interaction. Finally, we propose \textit{Teacher Confidence Weighting} to mitigate unreliable supervision under out-of-distribution observations, leading to more stable and effective multi-task optimization.



We validate \textbf{MF-OPD} through comprehensive simulation and real-world experiments. In RoboTwin2.0 simulation, \method{} reaches $80.3\%$ average success, close to the specialist upper bound of $80.8\%$ and $8.5$ points above Off-Policy Distillation. On the real robot, it achieves $80.0\%$ average success, outperforming Joint SFT by $33.3$ points and Off-Policy Distillation by $28.3$ points while remaining deployable as a single policy.

Our contributions are summarized as follows. 1) We propose \textbf{MF-OPD}, to the best of our knowledge the first On-Policy Distillation framework for flow-based VLA models, enabling effective multi-task post-training. 2) We introduce an \textit{Offline Observation Buffer} and \textit{Teacher Confidence Weighting}, enabling practical on-policy distillation for real-world robots while mitigating unreliable teacher supervision under out-of-distribution observations. 3) Extensive simulation and real-robot experiments demonstrate that \textbf{MF-OPD} consistently improves multi-task manipulation performance across diverse manipulation tasks.


    
    


\section{Related Work}

\paragraph{Vision--language--action models and post-training.}
Vision--language--action (VLA) models have rapidly advanced by adapting large vision--language models to robotic control. Early methods, such as RT-2~\citep{zitkovich2023rt} and OpenVLA~\citep{kim2024openvla}, formulate policy learning as autoregressive prediction over discretized action tokens. More recent approaches, including Diffusion Policy~\citep{dp}, $\pi_0$~\citep{pi0}, and $\pi_{0.5}$~\citep{pi0.5}, instead generate continuous action trajectories using diffusion or flow matching, leading to stronger action modeling and improved manipulation performance. To further improve pretrained VLAs, recent studies have explored post-training, such as supervised fine-tuning (OpenVLA-OFT~\citep{openvla-oft}, ChatVLA~\cite{zhou2025chatvla}), reinforcement learning ($\pi_{\rm RL}$~\citep{pirl}, SimpleVLA-RL~\cite{li2025simplevla}, ReinFlow~\citep{zhang2026reinflow}). While these methods achieve substantial gains on individual tasks, most focus on task-specific adaptation or single-task optimization, leaving effective multi-task post-training largely underexplored.  

\paragraph{On-policy distillation.}
On-policy distillation (OPD) was originally proposed for large language models to reduce exposure bias by distilling a frozen teacher on trajectories generated by the student policy~\citep{gu2024minillm,gkd}. Beyond LLMs, similar ideas have been extended to vision--language models for improving multimodal reasoning~\cite{gu2026co}, and to diffusion or flow models for text-to-image generation, where distillation objectives are defined over denoising or flow trajectories~\citep{li2026diffusionopd,flow-opd,zhou2026danceopd}. More recently, VLA-OPD~\citep{vla-opd} introduces OPD into robotic manipulation by performing reverse-KL distillation over discrete action-token VLAs, effectively bridging offline SFT and online RL. However, existing OPD methods either assume autoregressive policies or image-generation dynamics and therefore cannot be directly applied to flow-based VLA policies. Our work extends OPD to continuous flow-based action generation and further addresses the practical challenges of real-world robotic deployment through an Offline Observation Buffer and Teacher Confidence Weighting.

\begin{figure*}[t]
\centering
\includegraphics[width=0.9\textwidth]{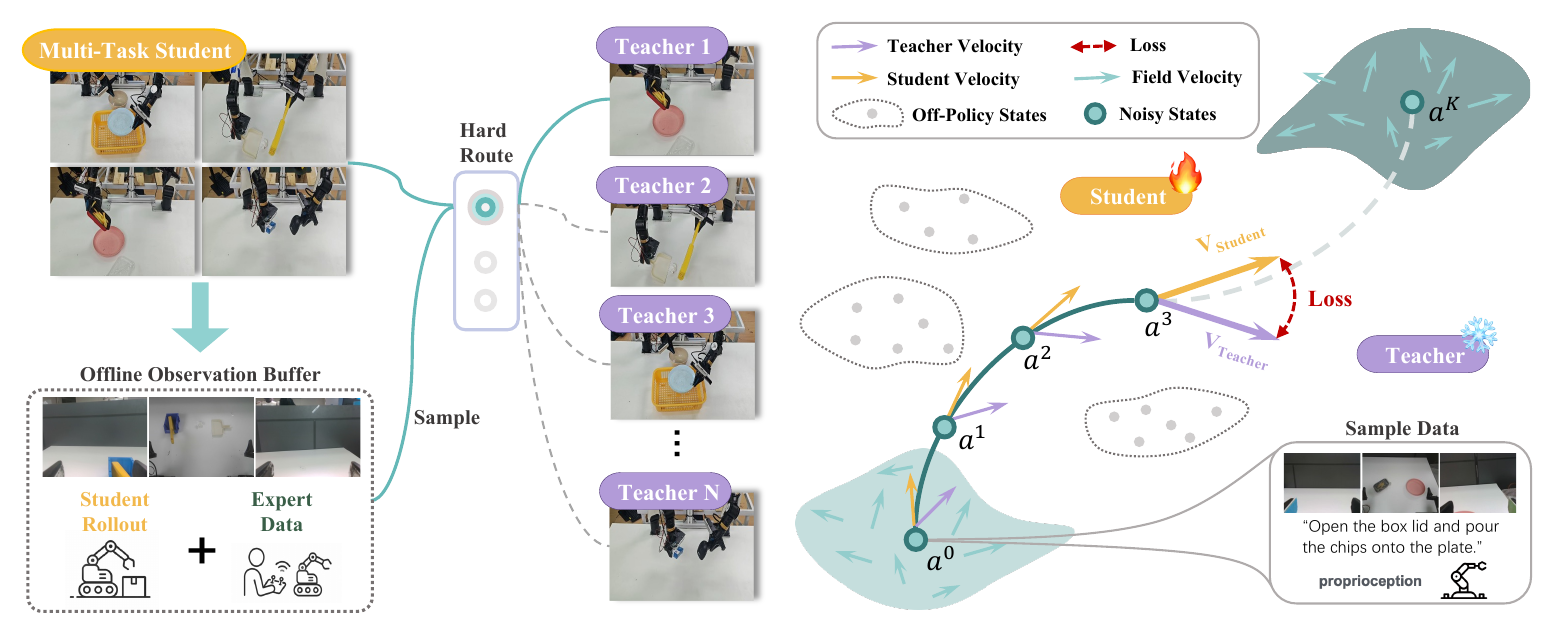}
\caption{Method overview of \method{}.
A multi-task student is rolled out in the environment to collect an
offline observation buffer.
Each observation is hard-routed to the corresponding frozen teacher, and
the student is optimized by on-policy distillation with
teacher confidence weighting.}
\label{fig:method}
\end{figure*}

\section{Method}
\label{sec:method}

\method{} distills frozen single-task flow experts into one
multi-task student.
The core difficulty is that a flow VLA has no tractable action
likelihood, so standard OPD cannot be applied directly.
We address this by treating flow generation as a short Gaussian Markov
chain with exact per-step transition densities, then optimizing a dense
reverse-KL objective on student-visited observations.
The method combines offline environment rollouts, hard routing to
per-task teachers, and teacher confidence weighting for effective training.

\subsection{Preliminaries}
\label{sec:prelim}

\paragraph{Problem statement.}
We consider robotic manipulation as a sequential decision-making problem.
At each control step $t$, the robot receives multi-view RGB observations
$o_t=\{o_t^{c}\}_{c\in\mathcal{S}}$ from a fixed set of camera viewpoints
$\mathcal{S}$, a natural-language instruction $\ell$, and the proprioceptive
state $s_t$.
Conditioned on these inputs, the policy predicts an action chunk of length
$p$,
\begin{equation}
\label{eq:action-chunk}
a_{t:t+p-1}
=
(a_t,\ldots,a_{t+p-1})
\in\mathbb{R}^{D},
\end{equation}
where $D=p\times d_a$ and $d_a$ is the per-step action dimension.
For simplicity, we denote the conditioning inputs by
$o:=(o_t,s_t,\ell)$ and the predicted action chunk by
$a:=a_{t:t+p-1}$. We study \emph{multi-task} manipulation: a finite set of tasks
$\mathcal{M}=\{1,\ldots,N\}$, each with its own instruction $\ell_m$.
Per-task training can yield strong specialist policies, but deploying
one model per task is costly and does not scale.
Our goal is a \emph{single} flow VLA that follows diverse instructions
while matching the behavior of frozen single-task experts.

\paragraph{Flow matching policies.}
Recent vision--language--action policies~\citep{pi0,pi0.5} generate action chunks via flow matching.
Starting from Gaussian noise $a^0\sim\mathcal{N}(0,I)$, the policy
iteratively integrates a learned velocity field
$v_\theta(a^k,\tau_k,o)$ over $K$ denoising steps,
\begin{equation}
\label{eq:flow-infer}
a^{k+1}
=
a^k
-
\Delta\tau_k\,
v_\theta(a^k,\tau_k,o),
\end{equation}
where $\tau_0>\cdots>\tau_K$ are discretized flow-time steps.
The final sample $a^K$ is taken as the predicted action chunk.
This sampling process induces an implicit policy distribution
$\pi_\theta(a\mid o)$, whose density is generally intractable,
preventing the direct application of likelihood-based policy optimization objectives~\cite{zhang2026reinflow}.

\paragraph{On-policy distillation.}
On-policy distillation (OPD)~\citep{gu2024minillm,gkd}
optimizes a student policy $\pi_\theta$ to match a frozen teacher
$\pi_\phi$ by minimizing the reverse KL divergence under the student's
state distribution,
\begin{equation}
\label{eq:opd-rkl}
\mathcal{L}_{\mathrm{OPD}}
=
\mathbb{E}_{o\sim d_{\pi_\theta}}
\Bigl[
D_{\mathrm{KL}}
\bigl(
\pi_\theta(\cdot\mid o)
\,\|\, 
\pi_\phi(\cdot\mid o)
\bigr)
\Bigr].
\end{equation}
Unlike behavior cloning, which supervises only expert-visited states,
OPD corrects errors under the student's own visitation distribution.
For autoregressive policies, the sequence-level reverse KL further
decomposes into token-wise objectives,
\begin{equation}
\label{eq:token-rkl}
\begin{split}
&D_{\mathrm{KL}}
\bigl(
\pi_\theta(\cdot\mid o)
\,\|\,
\pi_\phi(\cdot\mid o)
\bigr)\\
&=
\mathbb{E}_{y\sim\pi_\theta}
\sum_{j=1}^{L}
D_{\mathrm{KL}}
\bigl(
\pi_\theta(\cdot\mid y_{<j},o)
\,\|\,
\pi_\phi(\cdot\mid y_{<j},o)
\bigr),
\end{split}
\end{equation}
yielding dense supervision along the generation trajectory.
However, flow matching policies do not admit tractable densities
$\log\pi_\theta(a\mid o)$, making Eqs.~\eqref{eq:opd-rkl}
and~\eqref{eq:token-rkl} inapplicable.
In the next section, we derive an equivalent reverse-KL objective over
the flow trajectory.

\begin{figure*}[!t]
\centering
\includegraphics[width=1.0\textwidth]{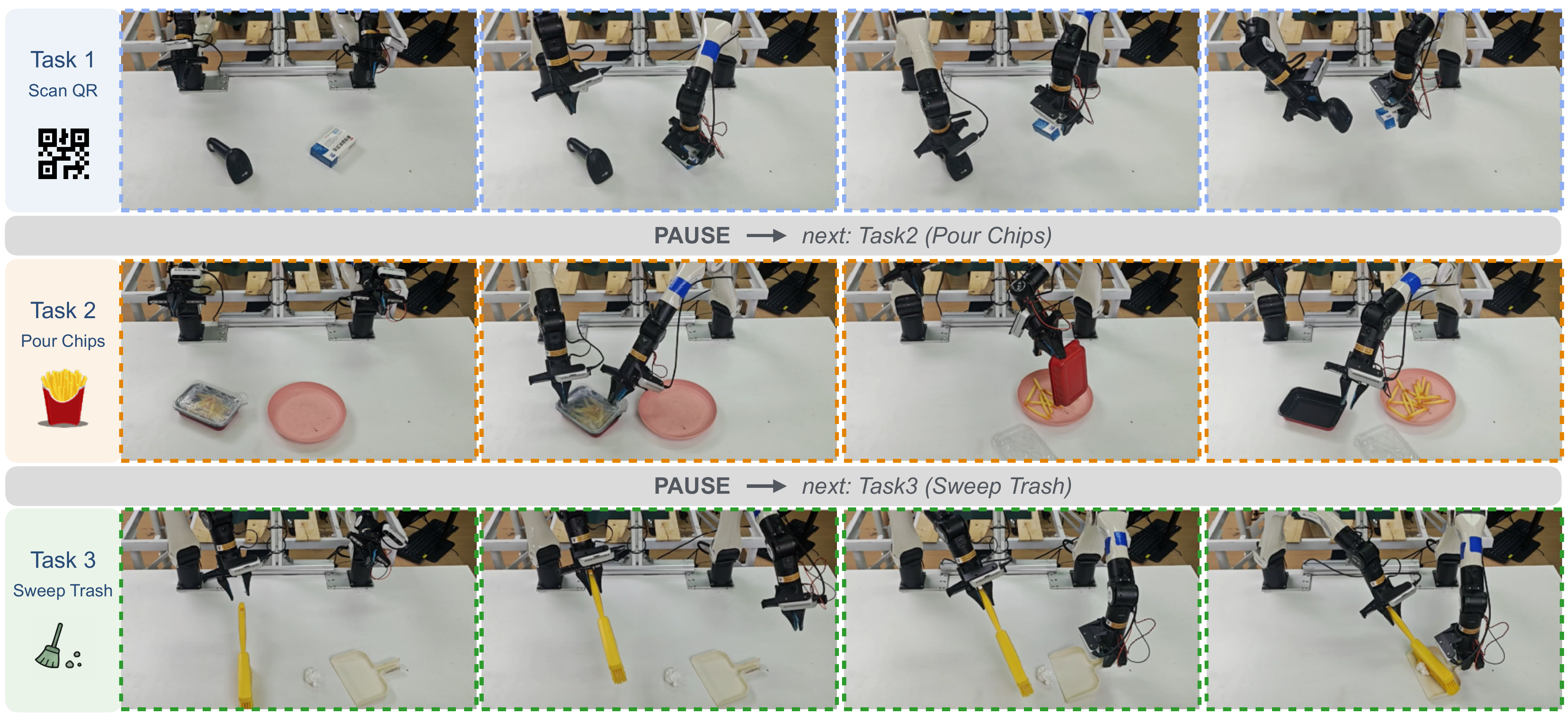}
\caption{Qualitative real-robot rollouts of the multi-task \method{} student on Scan QR, Pour Chips, and Sweep Trash.
A single distilled checkpoint completes all three skills: the operator
stops the current episode, issues a new task instruction, and places the corresponding objects. Note that no specialist checkpoint switching is required.}
\label{fig:demo}
\end{figure*}

\subsection{OPD for Flow Matching Policies}
\label{sec:opd-flow}

\paragraph{Gaussian transition model.}
The deterministic update in Eq.~\eqref{eq:flow-infer} induces Dirac
transition kernels with undefined log densities.
Following ReinFlow~\citep{zhang2026reinflow}, we inject learnable isotropic
Gaussian noise into each integration step,
\begin{equation}
\label{eq:sde-step}
a^{k+1}
=
a^k
-
\Delta\tau_k\,v_\theta^k
+
\sigma_{\theta'}^k\varepsilon_k,
\end{equation}
where
$v_\theta^k:=v_\theta(a^k,\tau_k,o)$,
$\sigma_{\theta'}^k:=\sigma_{\theta'}(a^k,\tau_k,o)$,
and
$\varepsilon_k\sim\mathcal{N}(0,I)$.
Each step therefore defines the Gaussian transition
\begin{equation}
\label{eq:gauss-trans}
\pi_\theta(a^{k+1}\mid a^k,o)
=
\mathcal{N}
\!\left(
a^{k+1};
\mu_\theta^k,
(\sigma_{\theta'}^k)^2I
\right),
\end{equation}
where
$
\mu_\theta^k
=
a^k
-
\Delta\tau_kv_\theta^k.
$
Assuming a shared prior
$a^0\sim\mathcal{N}(0,I)$,
the trajectory distribution satisfies
\begin{equation}
\label{eq:chain-logp}
\log\pi_\theta(\bar a\mid o)
=
\log p(a^0)
+
\sum_{k=0}^{K-1}
\log\pi_\theta(a^{k+1}\mid a^k,o),
\end{equation}
where
$\bar a=(a^0,\ldots,a^K)$.

\paragraph{Trajectory-level reverse KL.}
Instead of optimizing the intractable reverse KL over the terminal action
distribution, we optimize the reverse KL over the tractable trajectory
distribution induced by Eq.~\eqref{eq:chain-logp}.
Parameterizing the teacher analogously with velocity field $v_\phi$,
the reverse KL decomposes over Markov transitions,
\begin{equation}
\label{eq:opd-loss}
\begin{split}
\mathcal{L}_{\mathrm{OPD}}
&=
\mathbb{E}_{o\sim d_{\pi_\theta}}
\;
\mathbb{E}_{\bar a\sim\pi_\theta(\cdot\mid o)}
\sum_{k=0}^{K-1}
D_{\mathrm{KL},k},\\
D_{\mathrm{KL},k}
&=
D_{\mathrm{KL}}
\bigl(
\pi_\theta(\cdot\mid a^k,o)
\,\|\,
\pi_\phi(\cdot\mid a^k,o)
\bigr).
\end{split}
\end{equation}
This provides dense supervision over intermediate flow states,
analogous to token-wise OPD for autoregressive model training.

\paragraph{Closed-form objective.}
Substituting the Gaussian transitions in Eq.~\eqref{eq:gauss-trans}
into Eq.~\eqref{eq:opd-loss}, each $D_{\mathrm{KL},k}$ becomes the
reverse KL between two isotropic Gaussians in $\mathbb{R}^{D}$
(Eq.~\eqref{eq:action-chunk}):
\begin{equation}
\label{eq:kl-closed}
\begin{split}
D_{\mathrm{KL},k}
&=
D\log\frac{\sigma_\phi^k}{\sigma_{\theta'}^k}
+
\frac{D(\sigma_{\theta'}^k)^2}
{2(\sigma_\phi^k)^2}
+
\frac{\|\mu_\theta^k-\mu_\phi^k\|^2}
{2(\sigma_\phi^k)^2}
-
\frac{D}{2}.
\end{split}
\end{equation}
Since single-task teachers are deterministic, they do not specify
transition variances.
We therefore reuse the student's variance for both teacher and student,
i.e.,
$\sigma_\phi^k=\sigma_{\theta'}^k=:\sigma_k$,
and evaluate both velocity fields at the same
$(a^k,\tau_k,o)$.
Substituting
$\mu_\theta^k-\mu_\phi^k
=
-(v_\theta^k-v_\phi^k)\Delta\tau_k$
into Eq.~\eqref{eq:kl-closed} yields
\begin{equation}
\label{eq:velocity-mse}
D_{\mathrm{KL},k}
=
\frac{\Delta\tau_k^2}{2\sigma_k^2}
\|v_\theta^k-v_\phi^k\|^2.
\end{equation}
We optimize Eq.~\eqref{eq:velocity-mse} while stopping gradients through
$a^k$.
During inference, we set
$\sigma_{\theta'}\rightarrow0$
to recover the original deterministic flow solver.

\subsection{Multi-task Offline On-Policy Distillation}
\label{sec:offline-opd}
The per-step loss above is most effective on observations the student actually visits and on denoising chains drawn from the current student at each update.
A fully online actor--learner loop would meet this requirement but is
costly on physical robots. We instead collect observations from batched student rollouts offline and resample on-policy denoising trajectories during optimization, trading some buffer freshness for much lower interaction cost.


\paragraph{Single-task teachers.}
For each task $m\in\mathcal{M}$, we use a strong single-task flow expert as a frozen teacher. The distillation stage only requires a per-task velocity field $v_{\phi_m}$ with the same flow architecture as the student; how that expert was trained is orthogonal to our objective. In our experiments, specialists come from task-specific RL (ReinFlow-style RL in simulation~\cite{zhang2026reinflow, pirl} and real-robot RL on hardware~\cite{gigabrain0.5m, pi0.6}), but other strong single-task policies trained on the same backbone are equally valid. We freeze each $v_{\phi_m}$ and keep it fixed while the multi-task student is optimized.

\paragraph{Offline observation buffer.}
Training solely on expert demonstrations supervises only expert-visited states and therefore fails to supervise states encountered by the student during execution. To expose the policy to its own observation distribution without requiring online interaction during optimization, we maintain an offline buffer of student observations. Specifically, we periodically roll out a frozen student checkpoint in the environment and record only the conditioning inputs $o=(o_t,s_t,\ell)$ encountered along the trajectories, without storing environment rewards. Between two collection phases, optimization proceeds entirely offline using the buffered observations. Importantly, the buffered observations are reused, whereas the denoising trajectory is regenerated by the \emph{current} student for every sampled observation at each optimization step. Consequently, flow supervision remains on-policy with respect to the current student, while environment interaction is confined to periodic observation collection.

\paragraph{Teacher confidence weighting.}
Although student-rollout observations improve coverage beyond expert demonstrations, they may not provide equally reliable supervision signals. Observations for which the teacher prediction is unstable can lead to unreliable velocity targets, and uniformly weighting all distillation targets may introduce noisy supervision.
We reweight the distillation loss by an observation-dependent confidence
$w$:
\begin{equation}
\label{eq:weighted-opd}
\mathcal{L}
=
\mathbb{E}_{o\sim\mathcal{D}}
\mathbb{E}_{\bar a\sim\pi_\theta(\cdot\mid o)}
\bigl[w\sum_{k=0}^{K-1}D_{\mathrm{KL},k}\bigr],
\end{equation}
where $\mathcal{D}$ mixes demonstration and student-rollout observations
and each $D_{\mathrm{KL},k}$ follows Eq.~\eqref{eq:velocity-mse} with the
routed teacher $v_{\phi_m}^k$.
Setting $w{=}1$ recovers uniform supervision.

Since deterministic teachers provide no explicit uncertainty, we measure the reliability of teacher predictions through their sensitivity to local observation perturbations.
We fix $(a^0,\tau_0)$ and query the routed teacher $Q$ times on perturbed
observations $\tilde o^{(1)},\ldots,\tilde o^{(Q)}$.
Each perturbation applies mild brightness change, Gaussian noise, and pixel
shift to every camera view independently.
Let
$\hat v_i^{(q)}=v_{\phi_m}(a^0,\tau_0,\tilde o^{(q)})_i$.
The uncertainty proxy is the mean per-dimension velocity variance:
\begin{equation}
\label{eq:teacher-u}
u
=
\frac{1}{D}
\sum_{i=1}^{D}
\mathrm{Var}_{m=1}^{Q}
\bigl[\hat v_i^{(q)}\bigr].
\end{equation}
Large $u$ means the teacher disagrees across nearby observations.
The confidence weight is
\begin{equation}
\label{eq:teacher-w}
w=\exp\!\Bigl(-\beta\,\frac{u}{u_0}\Bigr),
\end{equation}
where $u_0$ is a per-task reference scale estimated from held-out successful
rollouts and $\beta>0$ is a fixed calibration constant.
We compute $u$ once per observation and reuse the same $w$ for all $K$
denoising steps.

\subsection{Training Overview}
\label{sec:training-overview}
Algorithm~\ref{alg:opd} summarizes the full pipeline.
Over $R$ collection rounds, we first roll out the current student
checkpoint to obtain $\mathcal{D}_{\mathrm{stu}}$, then form the
training buffer
$\mathcal{D}{=}\mathcal{D}_{\mathrm{demo}}\cup\mathcal{D}_{\mathrm{stu}}$.
Each minibatch mixes expert demonstrations with student-visited
observations.
The instruction $\ell$ hard-routes every sample to one frozen teacher
$v_{\phi_m}$, and the current student resamples its denoising chain at
each update.
We estimate teacher confidence weight from $Q$ perturbed teacher
queries, optimize Eq.~\eqref{eq:weighted-opd} with stop-grad on each
$a^k$ and no environment reward, then optionally recollect
$\mathcal{D}_{\mathrm{stu}}$ with the updated checkpoint for the next
round.
After training, $\sigma_{\theta'}$ is removed and only $v_\theta$ is
deployed with $K$ ODE steps.


\begin{algorithm}[tb]
\caption{Offline On-Policy Distillation for Multi-Task Flow VLAs}
\label{alg:opd}
\textbf{Input}: $N$ frozen teachers $\{v_{\phi_m}\}$; student
$(v_\theta,\sigma_{\theta'})$; demos $\mathcal{D}_{\mathrm{demo}}$;
flow steps $K$; perturbation count $Q$; collection rounds $R$\\
\textbf{Output}: deployable ODE policy $v_\theta$
\begin{algorithmic}[1]
\FOR{collection round $r=1$ \TO $R$}
  \STATE Roll out the current student checkpoint to collect
  $\mathcal{D}_{\mathrm{stu}}$; store only $o{=}(o_t,s_t,\ell)$
  \STATE $\mathcal{D}\leftarrow\mathcal{D}_{\mathrm{demo}}\cup\mathcal{D}_{\mathrm{stu}}$
  \FOR{each training iteration}
    \STATE Sample $\{o\}$ from $\mathcal{D}$; 
    \STATE Route each $o$ to teacher $m$ via $\ell$;
    \STATE Sample $a^{0}\!\sim\!\mathcal{N}(0,I)$; for $k{=}0..K{-}1$,
    draw $a^{k+1}$ with Eq.~\eqref{eq:sde-step}
    \STATE Fix $(a^{0},\tau_0)$; estimate $u$ via Eq.~\eqref{eq:teacher-u} and
    set $w$ via Eq.~\eqref{eq:teacher-w}
    \STATE $\mathcal{L}\leftarrow 0$
    \FOR{$k=0$ \TO $K{-}1$}
      \STATE Stop-grad $a^{k}$; evaluate $v_\theta^{k}$, $\sigma_{\theta'}^{k}$, and $v_{\phi_m}^{k}$
      \STATE $\mathcal{L}\leftarrow\mathcal{L}+w\,D_{\mathrm{KL},k}$
        \COMMENT{Eqs.~\eqref{eq:velocity-mse},~\eqref{eq:weighted-opd}}
    \ENDFOR
    \STATE Update $(v_\theta,\sigma_{\theta'})$ by descending $\mathcal{L}$
  \ENDFOR
\ENDFOR
\STATE \textbf{return} $v_{\theta}$; deploy with $\sigma_{\theta'}\!\rightarrow\!0$ and
$K$ ODE steps
\end{algorithmic}
\end{algorithm}


\begin{table*}[!t]
\centering
\setlength{\tabcolsep}{1mm}
{\small
\begin{tabular}{lcccccc}
\toprule
Method
  & \makecell{multi-\\task}
  & \makecell{pick dual\\bottles}
  & \makecell{place phone\\stand}
  & \makecell{put object\\cabinet}
  & \makecell{stack blocks\\two}
  & Avg \\
\midrule
Specialist Experts
  & $\times$ & 81 & 76 & 86 & 80 & 80.8 \\
\midrule
RDT~\citep{liu2025rdt}
  & \checkmark & 22 & 8 & 18 & 2 & 12.5 \\
$\pi_0$~\citep{pi0}
  & \checkmark & 50 & 44 & 66 & 45 & 51.2 \\
$\pi_{0.5}$~\citep{pi0.5}
  & \checkmark & 56 & 48 & 75 & 65 & 61.0 \\
\midrule
\rowcolor{gray!15}
\multicolumn{7}{l}{\textit{Based on $\pi_{0.5}$}} \\
Joint SFT (More Training)
  & \checkmark & 57 & 49 & 71 & 82 & 64.8 \\
Off-Policy Distillation
  & \checkmark & 68 & 65 & 78 & 76 & 71.8 \\
Ours (MF-OPD)
  & \checkmark & 84 & 72 & 86 & 79 & 80.3 \\
\bottomrule
\end{tabular}
}
\caption{Main results on RoboTwin2.0 (success rate, \%).
\checkmark{} denotes a single multi-task policy, and $\times$ denotes per-task specialists.
The top block reports specialist experts, the middle block reports reference multi-task policies, and the bottom block compares training methods on the same $\pi_{0.5}$ backbone.}
\label{tab:sim-a}
\end{table*}

\begin{table}[t]
\centering
\setlength{\tabcolsep}{1mm}
\begin{tabular}{lcccc}
\toprule
Method
  & \shortstack{Scan\\QR}
  & \shortstack{Pour\\Chips}
  & \shortstack{Sweep\\Trash}
  & Avg \\
\midrule
Specialist Experts
  & 90 & 85 & 90 & 88.3 \\
\midrule
$\pi_0$~\citep{pi0}
  & 40 & 30 & 35 & 35.0 \\
$\pi_{0.5}$~\citep{pi0.5}
  & 50 & 40 & 40 & 43.3 \\
\midrule
\rowcolor{gray!15}
\multicolumn{5}{l}{\textit{Based on $\pi_{0.5}$}} \\
Joint SFT (More Training)
  & 50 & 55 & 35 & 46.7\\
Off-Policy Distillation
  & 45 & 50 & 60 & 51.7 \\
Ours (MF-OPD)
  & 80 & 85 & 75 & 80.0 \\
\bottomrule
\end{tabular}
\caption{Real-robot multi-task results (success rate, \%).
Specialist Experts are per-task oracles; all other rows deploy a single policy.}
\label{tab:real}
\end{table}
\section{Experiments}
In this section, we present the experimental setup, including implementation details, compared methods, datasets, and evaluation metrics.
Subsequently, quantitative results in simulation and real-world settings are provided to demonstrate that the proposed \method{} can effectively distill single-task flow-VLA teachers into one multi-task student.
Finally, ablations examine the contribution of each component.
\subsection{Implementation Details}


We implement \method{} on the $\pi_{0.5}$ flow-VLA model~\citep{pi0.5}. We use a learning rate of $10^{-5}$ with the AdamW~\cite{adamw} optimizer ($\beta_1{=}0.9$, $\beta_2{=}0.95$) and a batch size of 32 per GPU. The model is trained for 20k steps. During distillation, we use $R{=}5$ buffer collection rounds and $Q{=}5$ perturbation queries for teacher confidence estimation. The hyperparameters $u_0$ and $\beta$ are set on a per-task basis. At inference, the policy generates actions using 10 denoising steps and predicts action chunks of length 50, following the deployment protocol of $\pi_{0.5}$. Additional details are provided in the Appendix.


\subsection{Compared Methods}
We compare against three reference policies: RDT~\citep{liu2025rdt}, $\pi_0$~\citep{pi0}, and
$\pi_{0.5}$~\citep{pi0.5}.
All controlled training experiments below fine-tune the same $\pi_{0.5}$ flow-VLA model.

\paragraph{Joint SFT.}
Joint SFT continues multi-task supervised fine-tuning on all target tasks for additional steps. In detail, 
we train for 50k steps on RoboTwin2.0 and the real-world tasks.
\paragraph{Off-Policy Distillation.}
Off-Policy Distillation only distills frozen single-task teachers into one multi-task student on expert demonstration observations.
Unlike \method{}, it does not train on student-visited rollouts, so
supervision remains on the teacher state distribution.

\paragraph{Specialist Experts.}
Specialist Experts are strong single-task policies, one per task.
We use them as frozen teachers during distillation and also report them as a per-task oracle upper bound at deployment.






\subsection{Simulation Benchmark Experiments}

\paragraph{Simulation setup.}
We conduct training and evaluation in the RoboTwin2.0 simulator using the hard split~\cite{chen2025robotwin}. To evaluate the effectiveness of \method{} for multi-task policy composition, we construct a four-task setting consisting of pick\_dual\_bottles~(108 steps), place\_phone\_stand~(119 steps), put\_object\_cabinet~(259 steps), and stack\_blocks\_two~(300 steps). The selected tasks cover both short horizon and long horizon manipulation scenarios. We distill four frozen single-task teacher policies into a single multi-task student. During evaluation, each task is executed for 100 rollouts under the hard split, and we report the task success rate.

\paragraph{Results.} Table~\ref{tab:sim-a} reports success rates on the four hard tasks.
\method{} reaches $80.3\%$ average success, approaching the specialist
oracle at $80.8\%$ while deploying a single multi-task policy.
It improves over the $\pi_{0.5}$ multi-task baseline by $19.3$ points
and over Joint SFT by $15.5$ points.
Compared with Off-Policy Distillation at $71.8\%$, supervising the
student on its own visited observations yields a further $8.5$-point
gain.
On {pick\_dual\_bottles}, \method{} even exceeds the
corresponding specialist ($84\%$ vs.\ $81\%$).
These results show that offline on-policy distillation of frozen
single-task teachers closes most of the gap to per-task experts without
keeping four deployable models.

\subsection{Real World Experiments}
\paragraph{Real-World Setup.}
We evaluate \method{} on an AgileX PiPER 6-DoF robotic arm equipped with a gripper.
The evaluation includes three real-world manipulation tasks: Scan QR, Pour Chips and Sweep Trash, with 20 trials per task for each method.
The student is pretrained on all three tasks, but its multi-task
performance is weak.
Each task has a frozen single-task teacher that performs well on its own task. Training uses 100 to 200 demonstrations per task, depending on task difficulty.
We distill the three teachers into one deployable multi-task student.

\paragraph{Results.} Table~\ref{tab:real} shows the same trend on the physical robot.
\method{} attains $80.0\%$ average success across Scan QR, Pour Chips,
and Sweep Trash, close to the specialist upper bound of $88.3\%$.
It outperforms Joint SFT by $33.3$ points and Off-Policy Distillation by $28.3$ points.
The real-robot gap between off-policy and on-policy distillation again
indicates that teacher feedback on student-reached states is critical
when transferring multi-task skills to hardware.


\subsection{Ablation Studies}
We study the contribution of each component on the same real-robot suite.

\begin{table}[t]
\centering
\setlength{\tabcolsep}{1mm}
\begin{tabular}{lcccccc}
\toprule
Variant
  & OOB
  & TCW
  & \shortstack{Scan\\QR}
  & \shortstack{Pour\\Chips}
  & \shortstack{Sweep\\Trash}
  & Avg \\
\midrule
Ours (full)
  & \checkmark & \checkmark
  & 80 & 85 & 75 & 80.0 \\
w/o OOB
  & --- & \checkmark
  & 60 & 45 & 55 & 53.3 \\
w/o TCW
  & \checkmark & ---
  & 75 & 75 & 70 & 73.3 \\
\bottomrule
\end{tabular}
\caption{Real-robot ablations (success rate, \%; 20 trials per task).
OOB: Offline Observation Buffer.
TCW: Teacher Confidence Weighting.
``---'' under a component means disabled.}
\label{tab:ablation}
\end{table}

\paragraph{Component ablations.}
Table~\ref{tab:ablation} isolates the Offline Observation Buffer (OOB) and Teacher Confidence Weighting (TCW).
Removing OOB drops average success from $80.0\%$ to $53.3\%$, close to Off-Policy Distillation.
This shows that supervising student-visited states is necessary for recovering from deployment errors that never appear in expert demonstrations.
Disabling TCW yields $73.3\%$: student rollouts still help, but uniform weighting of unreliable teacher targets costs $6.7$ points.
The two components are complementary. OOB expands supervision coverage, while TCW down-weights noisy targets within that coverage.

\begin{figure}[t]
\centering
\includegraphics[width=0.92\columnwidth]{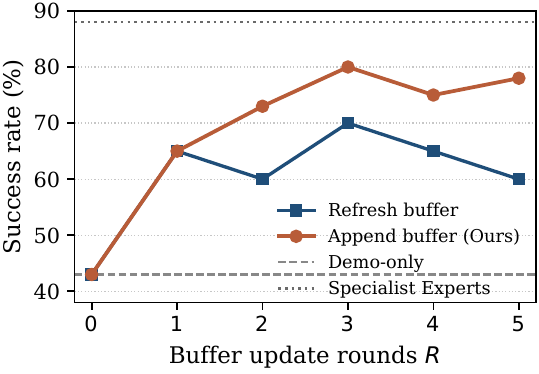}
\caption{Effect of the observation-buffer update strategy on real-robot average success.
\emph{Append} keeps past student observations; \emph{Refresh} replaces them each round.}
\label{fig:buffer-rounds}
\end{figure}

\paragraph{Buffer update strategy.}
Figure~\ref{fig:buffer-rounds} further compares how the buffer is updated as the number of collection rounds $R$ grows from $0$ (demos only) to $5$.
\emph{Append} keeps previously collected student observations and adds new ones.
\emph{Refresh} replaces the student buffer with the latest rollouts.
Both coincide at $R{\le}1$, where no history exists to keep or discard.
From $R{=}2$ onward, \textit{Append} rises quickly to $73\%$, peaks at $80\%$ near the specialist oracle at $R{=}3$, and remains stable thereafter.
\textit{Refresh} improves more slowly, peaks only at $70\%$, and shows larger swings.
Discarding past student states removes coverage that still helps correct recurring failures, so the teacher signal becomes more sensitive to the newest and often noisier rollouts.
These results support accumulating student-visited observations over rounds rather than refreshing the buffer in place.

\subsection{Real-Robot Multi-Task Visualization}
Figure~\ref{fig:demo} visualizes consecutive executions of Scan QR, Pour
Chips and Sweep Trash with a \emph{single} \method{} checkpoint.
After finishing one task, the operator simply stops the current episode,
provides a new language instruction, and places the corresponding objects on the workspace. The same policy then performs the next task without loading another model. This stop--reprompt--relayout interaction is closer to how a household or factory assistant would be used in practice.

\begin{figure}[t]
\centering
\includegraphics[width=\columnwidth]{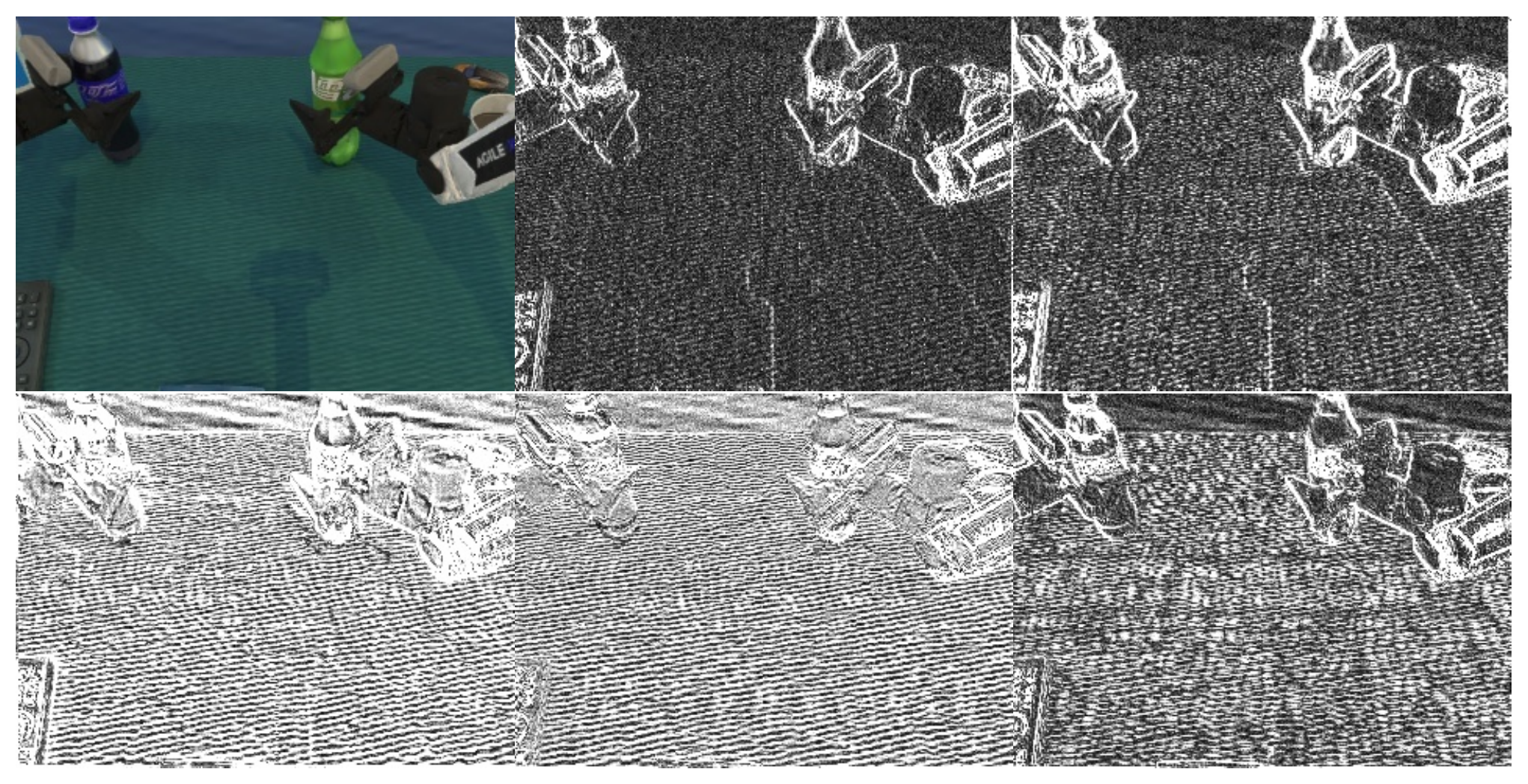}
\caption{Visualization of observation perturbations used for Teacher
Confidence Weighting.
}
\label{fig:vis-perturb}
\end{figure}

\paragraph{Observation perturbations for teacher confidence.}
Teacher Confidence Weighting estimates reliability from the teacher's
sensitivity to mild observation perturbations.
Figure~\ref{fig:vis-perturb} illustrates the image test-time augmentations
used in practice: starting from a real-robot observation, we apply small
noise, brightness, and color-jitter transforms across the available camera
views.
We keep this discussion qualitative and defer quantitative
analyses of perturbation strength and the
resulting confidence distribution to the Appendix.


\section{Conclusion and Limitations}
We presented \textbf{MF-OPD}, an on-policy distillation framework that
consolidates frozen single-task flow VLA teachers into one multi-task student.
By casting flow generation as a short Gaussian Markov chain, we obtain a
tractable reverse-KL objective that reduces to velocity matching under shared
transition variances.
An Offline Observation Buffer makes this supervision practical for robots by
storing student-visited observations offline, while Teacher Confidence
Weighting down-weights unstable teacher signals on out-of-distribution inputs.
Across RoboTwin2.0 Hard four-task composition and three real-robot skills,
\method{} approaches specialist experts with a single deployable policy and
substantially outperforms joint SFT and off-policy distillation.

\bibliography{aaai2027}


\end{document}